%% file: main.tex
\documentclass[11pt,a4paper]{article}
\usepackage[T1]{fontenc}
\usepackage[utf8]{inputenc}
\usepackage[margin=27mm,includefoot,footskip=9mm]{geometry}
\usepackage{amsmath}
\usepackage{newtxtext,newtxmath}
\usepackage{microtype}
\usepackage{graphicx,booktabs,tabularx,flafter}
\usepackage[font=small,labelfont=bf,labelsep=period]{caption}
\usepackage[round,authoryear]{natbib}
\usepackage[hyphens]{url}
\usepackage{xcolor}
\definecolor{inkblue}{HTML}{174965}
\usepackage[unicode,colorlinks,allcolors=inkblue]{hyperref}
\hypersetup{
  pdftitle={Mamba-oil: A Compact State-Space Network with Physical Priors for Oil Spill Segmentation in SAR Imagery},
  pdfauthor={Artem Vrenev, Artem Malyshko, Anton Kanev},
  pdfsubject={Oil spill segmentation in synthetic aperture radar imagery},
  pdfkeywords={oil spill detection, SAR, Sentinel-1, semantic segmentation, Mamba}
}
\newcolumntype{Y}{>{\raggedright\arraybackslash}X}

\title{Mamba-oil: A Compact State-Space Network with\\
   Physical Priors for Oil Spill Segmentation in SAR Imagery}
\author{
   \href{https://orcid.org/0009-0002-2655-8638}{Artem Vrenev}\textsuperscript{*}\qquad
   \href{https://orcid.org/0009-0001-5448-6734}{Artem Malyshko}\qquad
   \href{https://orcid.org/0000-0002-0678-7700}{Anton Kanev}}
\date{}
\makeatletter
\renewcommand{\maketitle}{%
  \begin{center}
  {\LARGE\bfseries \@title\par}
  \vspace{1em}
  {\large \@author\par}
  \vspace{.55em}
  {\small Department of Information Processing and Control Systems\\
   Bauman Moscow State Technical University, Moscow 105005, Russia\par}
  \vspace{.35em}
  {\small
   \href{mailto:vrenevav@student.bmstu.ru}{vrenevav@student.bmstu.ru}\quad
   \href{mailto:malyyshkoav@student.bmstu.ru}{malyyshkoav@student.bmstu.ru}\quad
   \href{mailto:aikanev@bmstu.ru}{aikanev@bmstu.ru}\par}
  {\small\textsuperscript{*}Corresponding author\par}
  \end{center}%
}
\makeatother

\begin{document}
\maketitle

\begin{abstract}
\noindent Oil spill detection in synthetic aperture radar (SAR) imagery is hindered by a long-tailed class distribution and the systematic confusion of oil slicks with look-alike phenomena. Convolutional networks have limited receptive fields, whereas transformer- and state-space model (SSM)-based methods gain global context at the cost of large parameter budgets. We propose Mamba-oil, a hybrid network that augments a compact visual state-space (VSS) encoder with three priors: a local-variance input channel, a Haar low-frequency bottleneck branch, and prototype-based attention for the oil class. An asymmetric ConvSSM decoder with boundary-aware fusion and attention-gated skip connections restores spatial detail. The network is trained from scratch with a phase-scheduled composite loss designed to improve intersection over union (IoU). On the five-class Oil Spill Detection (M4D) benchmark, Mamba-oil achieves a mean intersection over union (mIoU) of 0.7251 and a look-alike IoU of 0.6123, outperforming the SSM-based OSDMamba by 2.26 and 13.66 percentage points, respectively, with 2.5 times fewer parameters (43.3 M vs. 110 M). Ablation studies quantify the contribution of each component. On the binary Deep-SAR Oil Spill (SOS) benchmark, it is the best of the methods compared under a common protocol on Sentinel-1 and ranks third on PALSAR. Explicit physical priors thus offer an efficient alternative to scaling model capacity.
\end{abstract}

\section{Introduction}

Oil spills remain one of the most damaging forms of anthropogenic impact on marine ecosystems. Natural seepage alone releases approximately 600,000 tonnes of crude oil per year~\citep{nrc2003} and accounts for about 47\% of the oil entering the marine environment~\citep{kvenvolden2003}, while acute spills from ships continue to occur despite a more than 90\% decrease in the frequency of large tanker spills since the 1970s~\citep{itopf2025}. Many of these events occur far from coastal infrastructure, where ground-based observation is impossible; operational monitoring therefore relies primarily on satellite synthetic aperture radar (SAR), in particular on Sentinel-1.

The physical basis of SAR oil spill detection is the damping of capillary--gravity waves by the oil film, which reduces backscatter and produces dark spots in the image. However, similar dark signatures are produced by low-wind areas, biogenic slicks, and the shadows of large objects. These look-alikes are the main source of false alarms, and separating them from oil requires both local radiometric cues and wider spatial context.

Detection methods have evolved from classical statistical and rule-based approaches~\citep{solberg1999,brekke2005} to deep convolutional neural networks (CNNs)~\citep{krestenitis2019,chen2018deeplab,ronneberger2015,zhu2022cbd} and, more recently, to state-space models (SSMs)~\citep{liu2024vmamba,chen2025osdmamba,wang2025osmamba}. Two problems nevertheless remain open. First, oil and look-alikes are still poorly separated: on the M4D benchmark, the intersection over union (IoU) for look-alikes in most published methods does not exceed approximately 0.56. Second, accuracy gains within the SSM family have been achieved by increasing model capacity; for example, OSDMamba~\citep{chen2025osdmamba} uses approximately \(110 \times 10^6\) parameters, which hinders deployment in operational monitoring pipelines.

To address these problems, we propose Mamba-oil, a compact hybrid network for five-class semantic segmentation of SAR images that relies on explicit physical priors rather than on increased capacity. The main contributions of this work are as follows:
\begin{itemize}
\item We design a hybrid architecture that combines a four-stage visual state-space (VSS) encoder with alternating omni- and zigzag-scanning, gated pre-scan re-injection (GPR) and an adaptive strip self-attention module (ASSAM) at the deepest stage, and an asymmetric ConvSSM decoder with a boundary-aware fusion block. The model contains \(43.3 \times 10^6\) parameters and is trained from scratch.
\item We introduce three complementary priors that target the oil/look-alike ambiguity: a parameter-free local-variance input channel, a Haar low-frequency branch injected into the bottleneck, and prototype-based attention for the oil class. Together, they account for less than 1.4\% of the model parameters.
\item We formulate a phase-scheduled, IoU-oriented loss that combines a frequency-ratio cross-entropy, multiclass Jaccard loss with logit-variation injection, and oil-specific Lovász-hinge, asymmetric Tversky, and multi-scale auxiliary terms.
\item We show that Mamba-oil achieves the highest mean IoU (mIoU, 0.7251) on M4D among the compared fully automatic methods with 2.5 times fewer parameters than OSDMamba, quantify the contribution of each component through ablation studies, and validate the model on the binary SOS benchmark.
\end{itemize}

\subsection{The Task of Oil Spill Segmentation in SAR Images}

The task is formulated as pixel-wise classification: each pixel of an image \(\mathbf{X} \in \mathbb{R}^{C \times H \times W}\) is assigned a class from the set \(\mathcal{Y} = \{\text{sea}, \text{oil}, \text{look-alike}, \text{ship}, \text{land}\}\). Here \(C\) is the number of channels, and \(H\) and \(W\) are the image height and width. The Oil Spill Detection dataset, hereafter referred to as M4D~\citep{krestenitis2019,krestenitis2019mmm}, is used as the reference benchmark. It consists of Sentinel-1 GRD-IW C-band images acquired in single-polarisation VV mode.

The class distribution in M4D is strongly long-tailed: sea accounts for approximately 86\% of all pixels, land for 9.8\%, oil for approximately 2.5\%, look-alikes for 1.4\%, and ships for less than 0.1\%~\citep{krestenitis2019}. Under such imbalance, a model trained with standard or class-weighted cross-entropy quickly reaches high accuracy on the dominant classes, whereas the rare classes---and in particular the oil/look-alike pair---contribute too weak a learning signal to be reliably separated.

\subsection{Review of Existing Approaches}

Existing methods can be broadly divided into three groups. The first group comprises classical methods~\citep{solberg1999,brekke2005,brekke2008}, which detect dark spots by thresholding the backscatter coefficient \(\sigma^0\), compute geometric and radiometric features of each spot, and classify it with a statistical or rule-based classifier. These methods are interpretable but have limited accuracy in heterogeneous scenes. The second group comprises convolutional encoder--decoder networks, including U-Net~\citep{ronneberger2015}, DeepLab v3+~\citep{chen2018deeplab}, and CBD-Net~\citep{zhu2022cbd}. Despite increases in scale, these models remain constrained by a local receptive field. A separate line of research comprises hybrid approaches based on the Segment Anything Model (SAM), such as SAM-OIL and YOLOv8-SAM~\citep{wu2024samoil}. Their vision transformer (ViT) encoders with global attention overcome this limitation, but at the cost of a very large number of parameters and a substantial domain gap between SAR data and the natural images on which SAM was pretrained.

The third group comprises models with a global receptive field. Transformers, such as SegFormer~\citep{xie2021segformer} and Swin-UperNet~\citep{liu2021swin}, capture global context through self-attention, but they typically rely on large-scale pretraining and incur a quadratic computational cost in the number of tokens, which limits their appeal for relatively small SAR datasets such as M4D. TransOilSeg~\citep{chai2025transoilseg} adapts a transformer to oil spill segmentation and uses transfer learning to combine multisource SAR datasets. State-space models, including VMamba~\citep{liu2024vmamba}, OSDMamba~\citep{chen2025osdmamba}, and OS-Mamba~\citep{wang2025osmamba}, provide comparable global coverage with complexity that is linear in the number of tokens, which has shifted research interest towards the Mamba family. Applying generic VMamba-style encoders to oil spill segmentation, however, faces two difficulties: one-dimensional selective scanning can disrupt the local spatial structure of compact and elongated slicks, and the absence of explicit physical priors hinders the separation of oil from look-alikes. OSDMamba~\citep{chen2025osdmamba} partially addresses the first difficulty through an asymmetric ConvSSM decoder with deep supervision, but achieves its accuracy with a model of approximately \(110 \times 10^6\) parameters. Concurrently, MambaMPD~\citep{chen2026mambampd} augments a VMamba encoder with a Haar wavelet decomposition at the input and edge-guided attention; however, it does not target the oil/look-alike ambiguity explicitly, and its look-alike IoU on M4D remains 0.4360.

In summary, several gaps remain in existing approaches: the explicit use of physical features, such as local variance and low-frequency responses; specialised attention to the rare target class; and an IoU-oriented composition of loss functions. These gaps motivate the architectural choices made in this work.

\subsection{Problem Formulation}

Formally, given a set of image--mask pairs \(\{(\mathbf{X}_i, \mathbf{Y}_i)\}_{i=1}^{N}\), where \(\mathbf{X}_i \in \mathbb{R}^{3 \times H \times W}\) is a three-channel representation of a SAR image in the format provided by the dataset (Section~\ref{sec:data}) and \(\mathbf{Y}_i \in \{0, \ldots, 4\}^{H \times W}\) is the corresponding five-class mask, the objective is to learn a mapping \(f_{\theta}\colon \mathbf{X} \mapsto \mathbf{Y}\) that achieves the highest possible mIoU on the test split. The parameters \(\theta\) are optimised on the training split by minimising the composite loss~\eqref{eq:total_loss}; the evaluation protocol, which follows that of the original M4D benchmark~\citep{krestenitis2019}, is described in Section~\ref{sec:training}.

The design is additionally constrained by the available computational resources, namely a single NVIDIA V100 GPU with 32 GB of memory. The number of trainable parameters should be substantially lower than that of existing SSM-based models for this task, and both training and inference must fit within 32 GB of GPU memory with a batch size of at least 8 using FP16 mixed precision.

The remainder of this paper is organised as follows. Section~\ref{sec:methods} describes the Mamba-oil architecture, the loss function, the datasets, and the training configuration. Section~\ref{sec:results} presents the comparison with state-of-the-art methods and the ablation studies. Section~\ref{sec:discussion} discusses the results and limitations, and Section~\ref{sec:conclusions} concludes the paper.

\section{Materials and Methods}\label{sec:methods}

\subsection{General Data Processing Scheme}\label{sec:overview}

\begin{figure}[htbp]
\centering
\includegraphics[width=\textwidth]{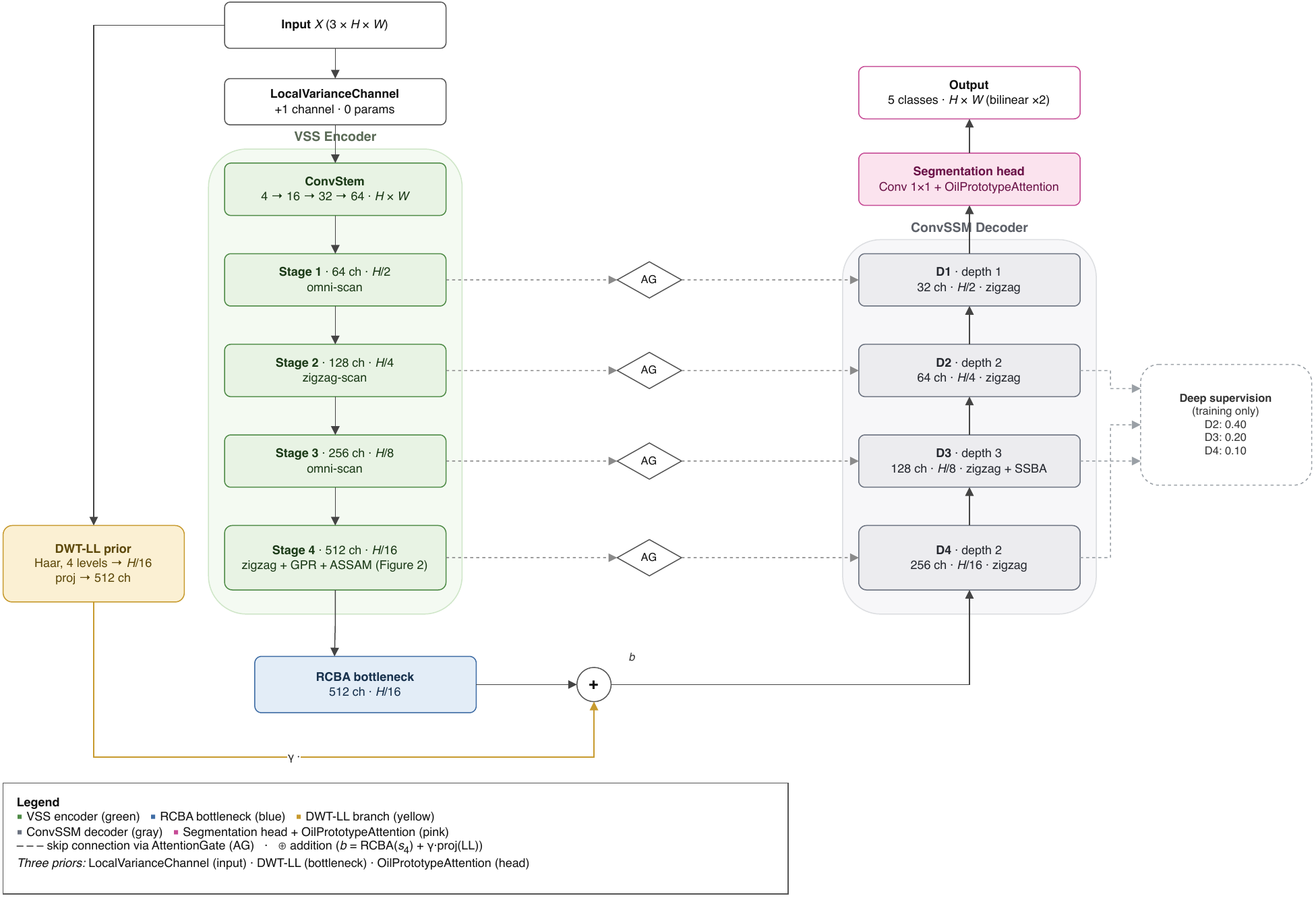}
\caption{Overall architecture of the Mamba-oil model. Green indicates the VSS encoder stages; blue indicates the bottleneck, a residual block with channel and spatial attention (RCBA) whose output is summed with the gated DWT-LL branch (yellow); grey indicates the ConvSSM decoder with a spatial-spectral boundary-aware (SSBA) module at stage D3; pink indicates the segmentation head with OilPrototypeAttention; dashed lines indicate skip connections through AttentionGate (AG). Deep supervision is used only during training.}
\label{fig:arch}
\end{figure}

The Mamba-oil architecture follows the encoder--bottleneck--decoder principle with three additional branches: a local-variance channel at the input, a gated bottleneck branch that uses the low--low subband of a Haar discrete wavelet transform (DWT-LL), and a prototype attention module in the segmentation head. The overall architecture is shown in Figure~\ref{fig:arch}.

The input image \(\mathbf{X} \in \mathbb{R}^{3 \times H \times W}\)---on M4D, a three-channel representation of the VV image in the format provided by the dataset, and on SOS, a single-channel SAR intensity image (HH or VV) replicated across three channels (Section~\ref{sec:data})---is passed to the LocalVarianceChannel module, which appends one local-variance channel without trainable parameters and forms a four-channel tensor. This tensor is processed by ConvStem, a sequence of three \(3 \times 3\) convolutions with stride 1, BatchNorm, and ReLU, which expands the number of channels as \(4 \rightarrow 16 \rightarrow 32 \rightarrow 64\) while preserving the full spatial resolution \(H \times W\). Downsampling is performed inside the VSS encoder: each of the four stages begins with a stride-2 convolution, so the stage outputs have resolutions \(H/2\), \(H/4\), \(H/8\), and \(H/16\), with 64, 128, 256, and 512 channels and depths (2, 2, 4, 2), respectively. Omni-scan is applied at stages 1 and 3, while zigzag-scan~\citep{yang2024plainmamba,hu2024zigma} is used at stages 2 and 4. In parallel, a four-level Haar LL decomposition reduces the input image to resolution \(H/16\), matching the bottleneck; the LL component is projected to 512 channels and additively injected into the output of the RCBA bottleneck through a learnable gate \(\gamma\). The asymmetric ConvSSM decoder with depths (2, 3, 2, 1) restores the spatial resolution; an SSBA block is connected at stage D3, skip connections pass through AttentionGate, and deep supervision is applied at stages D2--D4. The segmentation head is a \(1 \times 1\) convolution followed by the OilPrototypeAttention module, which acts on the oil channel only.

The distribution of parameters across the modules is presented in Table~\ref{tab:params}. The model contains \(43.29 \times 10^6\) parameters at inference. The largest share belongs to the ConvSSM decoder (approximately 57\%), whereas the encoder (ConvStem and the four VSS stages) accounts for approximately 31\%. The three additional branches together constitute less than 1.4\% of the total: LocalVarianceChannel contains no trainable parameters, and the DWT-LL branch and OilPrototypeAttention together add approximately \(0.6 \times 10^6\) parameters. Auxiliary heads used only during training (the multi-scale oil heads of Section~\ref{sec:loss}, fewer than \(10^3\) parameters) are not included in this count.

\input{tables/table-1.tex}

\subsection{Local-Variance Channel}\label{sec:lvc}

The damping of capillary waves makes the backscatter within an oil slick locally more homogeneous than that of the surrounding sea, whereas look-alikes often exhibit heterogeneous texture; such local statistics are a classical cue for oil/look-alike discrimination~\citep{brekke2005}. We therefore add a local-variance map to the input as an explicit prior.

For the greyscale projection \(g(p) = \frac{1}{3}\sum_{c} \mathbf{X}(c,p)\), the variance is computed in a \(7 \times 7\) window \(\Omega_p\) with a fixed box filter:
\begin{equation}
\sigma^2(p) = \frac{1}{|\Omega_p|}\sum_{q\in\Omega_p} g(q)^2 - \Bigl(\frac{1}{|\Omega_p|}\sum_{q\in\Omega_p} g(q)\Bigr)^{2}.
\label{eq:local_variance}
\end{equation}
The map is normalised per image by its maximum and concatenated with \(\mathbf{X}\), giving a four-channel input. The module has no trainable parameters and adds less than 0.1 GFLOPs at \(512 \times 512\).
\subsection{VSS-Based Encoder}\label{sec:encoder}

The encoder is a four-stage hierarchy of Visual State Space (VSS) blocks based on VMamba~\citep{liu2024vmamba}. Each block follows a pre-norm design: the tokens undergo layer normalisation (LN) and are processed by selective state-space scanning built on the S6 operator~\citep{gu2023mamba}, followed by a feed-forward network (FFN) sublayer (hidden dimension \(2C\)); both sublayers have residual connections.

The scanning pattern alternates across stages. Stages 1 and 3 use omni-scan, based on the four-directional cross-scan of VMamba~\citep{liu2024vmamba}: the feature map is traversed in row-major and column-major order and in the reverse of each, the four sequences are processed by a single SSM with shared weights, and the outputs are averaged. Stages 2 and 4 use zigzag-scan, a single boustrophedon pass in which consecutive rows are traversed in alternating directions, so that consecutive tokens remain spatial neighbours; it is similar in motivation to the continuous scanning of PlainMamba~\citep{yang2024plainmamba} and ZigMa~\citep{hu2024zigma} and requires one SSM pass instead of four.

\begin{figure}[htbp]
\centering
\includegraphics[width=\textwidth]{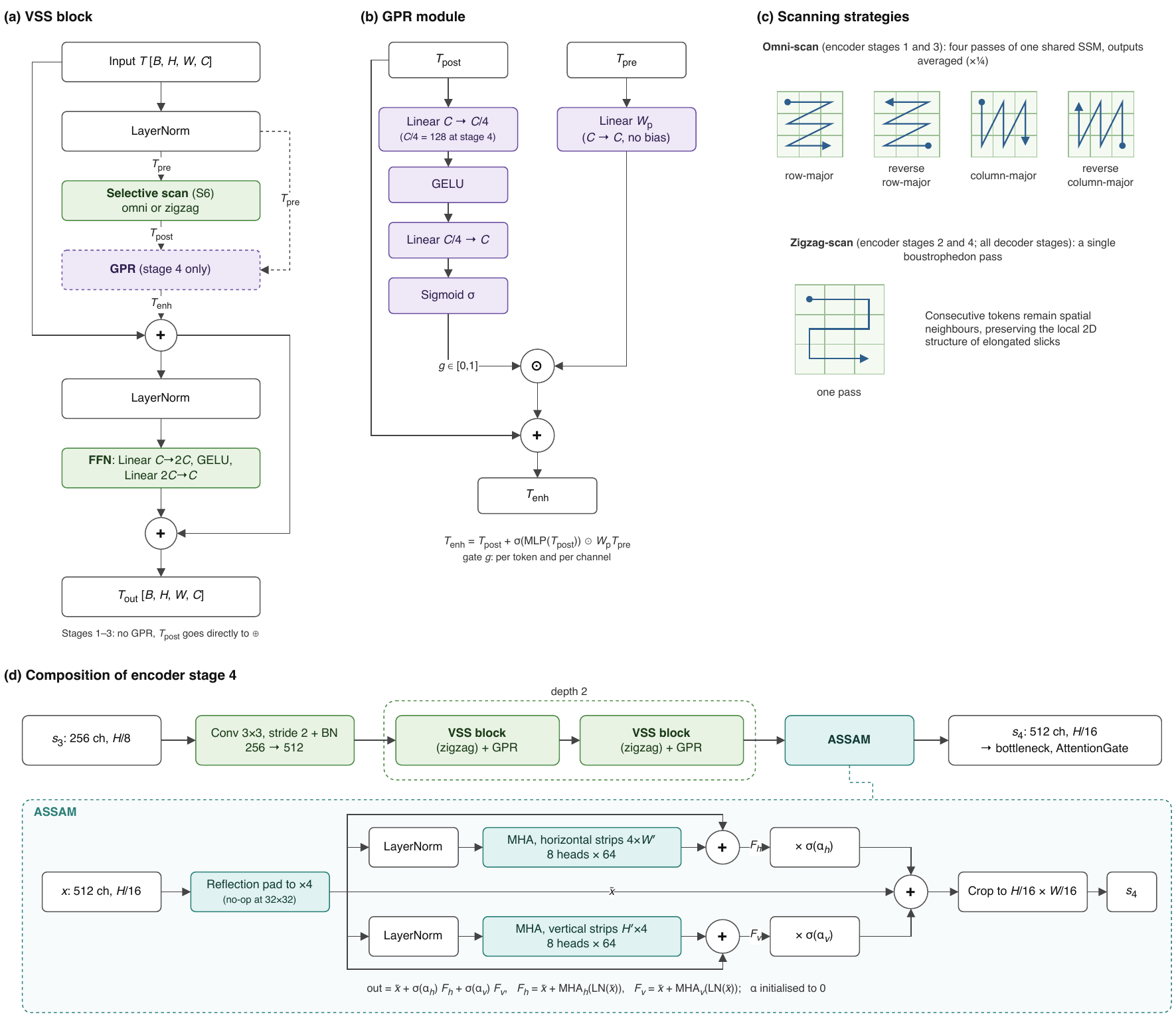}
\caption{Structure of the fourth encoder stage. (\textbf{a}) VSS block; the GPR module is used only in the blocks of stage 4. (\textbf{b}) GPR module. (\textbf{c}) Scanning strategies: omni-scan with four raster directions processed by a shared SSM and averaged (encoder stages 1 and 3) and zigzag-scan with a single boustrophedon pass (encoder stages 2 and 4 and all decoder stages). (\textbf{d}) Composition of stage 4: stride-2 downsampling, two VSS blocks with GPR, and the ASSAM module.}
\label{fig:stage4}
\end{figure}

The fourth stage contains two additional modules (Figure~\ref{fig:stage4}). The first, GPR (Gated Pre-scan Re-injection), addresses selective forgetting in one-dimensional scanning, where later tokens gradually lose the context of earlier ones. OS-Mamba~\citep{wang2025osmamba} addresses this problem with multi-head self-attention; GPR instead uses a lightweight gate that preserves linear complexity. Let \(\mathbf{T}_{\mathrm{pre}} = \operatorname{LN}(\mathbf{T})\) be the scan input and \(\mathbf{T}_{\mathrm{post}}\) the scan output; GPR re-injects the pre-scan tokens as
\begin{equation}
\mathbf{T}_{\mathrm{enh}} = \mathbf{T}_{\mathrm{post}} + \sigma\bigl(\operatorname{MLP}(\mathbf{T}_{\mathrm{post}})\bigr) \odot W_{p} \mathbf{T}_{\mathrm{pre}},
\label{eq:gpr}
\end{equation}
where the MLP is \(\operatorname{Linear}(C \rightarrow C/4)\)--GELU--\(\operatorname{Linear}(C/4 \rightarrow C)\), \(\sigma\) is the sigmoid, and \(W_{p}\) is a bias-free linear projection. The gate is computed from the scan output, so that for each token and channel the module decides how much of the pre-scan information to restore. GPR is used in both blocks of stage 4.

The second module, ASSAM (Adaptive Strip Self-Attention Module), is applied once after the VSS blocks of stage 4 and is inspired by cross-shaped window attention~\citep{dong2022cswin}. The input is reflection-padded to a multiple of 4, giving \(\tilde{\mathbf{x}}\), and processed in parallel by multi-head attention (MHA) with 8 heads of dimension 64 within horizontal strips of height 4 and vertical strips of width 4:
\begin{equation}
\operatorname{ASSAM}(\mathbf{x}) = \tilde{\mathbf{x}} + \sigma(\alpha_h)\,\mathbf{F}_h + \sigma(\alpha_v)\,\mathbf{F}_v,\qquad
\mathbf{F}_{d} = \tilde{\mathbf{x}} + \operatorname{MHA}_{d}\bigl(\operatorname{LN}(\tilde{\mathbf{x}})\bigr),\ \ d\in\{h,v\},
\label{eq:assam}
\end{equation}
after which the output is cropped back to the input size. The scalar gates \(\alpha_h\) and \(\alpha_v\) are initialised to zero (\(\sigma(0) = 0.5\)). Unlike CSWin, ASSAM uses two full-dimensional attention branches instead of splitting heads between directions, fuses them additively through learnable gates, and uses no positional encoding.

The depth configuration (2, 2, 4, 2) is lighter than the (2, 2, 9, 2) configuration of OSDMamba~\citep{chen2025osdmamba}, which initialises its encoder with ImageNet-pretrained weights. Since Mamba-oil is trained from scratch on the relatively small M4D dataset, we limit the third stage to four blocks to reduce the number of parameters and the risk of overfitting.
\subsection{Bottleneck: RCBA and Haar Low-Frequency Branch}\label{sec:bottleneck}

The bottleneck processes the output \(\mathbf{s}_4\) of the fourth encoder stage (\(H/16\), 512 channels) with an RCBA block and adds a low-frequency Haar response computed directly from the input image.

RCBA combines a ResNet-style residual block~\citep{he2016resnet} with sequential channel and spatial attention in the style of CBAM~\citep{woo2018cbam}, following the implementation of NOS-Net~\citep{cheng2026nosnet}: \(\operatorname{RCBA}(x) = \operatorname{ReLU}\bigl(\operatorname{SA}(\operatorname{CA}(r)) + x\bigr)\), where \(r\) is the output of a Conv\(3\times3\)--BN--ReLU--Conv\(3\times3\)--BN branch. Unlike canonical CBAM, the channel attention feeds the concatenated global average- and max-pooled vectors into a single MLP instead of applying a shared MLP to each; the spatial attention follows the original formulation.

Oil slicks, particularly mature ones, often appear as smooth low-frequency structures, whereas look-alikes more frequently show internal texture. The DWT-LL branch therefore applies a non-trainable four-level Haar low-pass transform~\citep{mallat1989} to the three-channel input \(\mathbf{X}\), using a depthwise stride-2 convolution at each level:
\begin{equation}
\mathrm{LL}^{(\ell)} = \bigl(\mathrm{LL}^{(\ell-1)} * h_{\mathrm{LL}}\bigr)\!\downarrow_2,\quad
h_{\mathrm{LL}} = \tfrac12\begin{bmatrix}1&1\\1&1\end{bmatrix},\quad
\mathrm{LL}^{(0)} = \mathbf{X},\ \ \ell=1,\dots,4.
\label{eq:dwt_ll}
\end{equation}
Up to a constant factor, this cascade is equivalent to \(16 \times 16\) average pooling, and \(\mathrm{LL}^{(4)} \in \mathbb{R}^{3 \times H/16 \times W/16}\) matches the bottleneck resolution. It is projected to 512 channels by Conv\(3\times3\)(\(3 \rightarrow 128\))--BN--ReLU--Conv\(3\times3\)(\(128 \rightarrow 512\))--BN and injected through a learnable scalar gate:
\begin{equation}
\mathbf{b} = \operatorname{RCBA}(\mathbf{s}_4) + \gamma \cdot \operatorname{proj}\bigl(\mathrm{LL}^{(4)}\bigr),\qquad \gamma_{\mathrm{init}} = 0.1,
\label{eq:dwt_inj}
\end{equation}
where the small initial value of \(\gamma\) ensures a stable start of training.
\subsection{Asymmetric Decoder: ConvSSM, AttentionGate, and SSBA}\label{sec:decoder}

The decoder follows the asymmetric ConvSSM scheme of OSDMamba~\citep{chen2025osdmamba}. Stages D4, D3, D2, and D1 contain 2, 3, 2, and 1 ConvSSM blocks and output 256, 128, 64, and 32 channels at resolutions \(H/16\), \(H/8\), \(H/4\), and \(H/2\), respectively. Each stage bilinearly upsamples its input to the resolution of the corresponding encoder feature, gates this skip feature with AttentionGate~\citep{oktay2018attention}, concatenates both, and applies two Conv\(3\times3\)--BN--ReLU layers followed by the ConvSSM blocks, each of which combines a convolutional residual block with one-dimensional selective scanning. Stage D4 receives the bottleneck output \(\mathbf{b}\) and the skip feature \(\mathbf{s}_4\). In each stage, the attention gate uses the coarser decoder features as the gating signal to suppress irrelevant background responses in the skip feature. Unlike the encoder, all decoder stages use zigzag-scan~\citep{hu2024zigma}, since during resolution recovery preserving local two-dimensional proximity in the scanned sequence is more important than multidirectional coverage.

At stage D3 (resolution \(H/8\)), the SSBA (Spatial-Spectral Boundary-Aware) module is inserted between the concatenation and the convolutions; it decomposes the concatenated features into local and global components and fuses them with learnable gating. The local branch combines three parallel subbranches: a deformable \(3 \times 3\) convolution~\citep{dai2017deformable}, which adapts the receptive field to irregular slick boundaries; soft-mask self-gating based on a sigmoid-normalised convolutional attention map; and two-dimensional Gaussian high-pass filtering of the features in the frequency domain (\(\sigma = 10\) frequency bins on the \(H/8\) grid), which emphasises edges. The three subbranches are fused by a \(1 \times 1\) convolution. The global branch applies SSM scanning to the flattened tokens, followed by two passes of criss-cross attention~\citep{huang2019ccnet} that aggregate context along rows and columns through a learnable scalar gate initialised to zero; a depthwise stride-2 convolution and a transposed convolution restore the spatial resolution. The local features \(\mathbf{F}_{\mathrm{local}}\) and global features \(\mathbf{F}_{\mathrm{global}}\) are fused by the BGGF (Boundary-Guided Gating Fusion) module into a pixel-wise convex combination modulated by a predicted boundary map:

\begin{equation}
g = \sigma\big(\phi([\mathbf{F}_{\mathrm{local}};\,\mathbf{F}_{\mathrm{global}};\,\tanh(e_{\mathrm{pred}})])\big),\qquad
\mathbf{F}_{\mathrm{fused}} = g\odot \mathbf{F}_{\mathrm{local}} + (1-g)\odot \mathbf{F}_{\mathrm{global}},
\label{eq:bggf}
\end{equation}
where \(\phi = \operatorname{Conv}_{1\times1}\circ\operatorname{ReLU}\circ\operatorname{BN}\circ\operatorname{Conv}_{3\times3}\) and \(e_{\mathrm{pred}} \in \mathbb{R}^{1 \times H/8 \times W/8}\) is a boundary map predicted from the local features by a boundary head without output activation. In the reported configuration, \(e_{\mathrm{pred}}\) receives no explicit supervision (Section~\ref{sec:loss}), so SSBA is trained exclusively through the segmentation objective and acts as a local--global gated feature mixer rather than as an explicitly supervised boundary detector. Removing SSBA reduces mIoU by 1.60 percentage points and the oil IoU by 5.29 percentage points (Table~\ref{tab:ablation_components}).

Deep supervision is applied to the outputs of stages D2, D3, and D4 with weights of 0.40, 0.20, and 0.10, respectively; the highest weight is assigned to D2 because its resolution is closest to that of the final head.
\subsection{Segmentation Head and Prototype-Based Attention for the Oil Class}\label{sec:head}

The segmentation head is a single \(1 \times 1\) convolution applied to the output of stage D1 (\(H/2 \times W/2\), 32 channels), followed by bilinear upsampling: \(\mathbf{z} = \operatorname{Up}_{2\times}\bigl(\operatorname{Conv}_{1\times1}(\mathbf{D}_1)\bigr) \in \mathbb{R}^{5 \times H \times W}\). The deep supervision heads at D2--D4 (Section~\ref{sec:decoder}) are analogous \(1 \times 1\) convolutions with interpolation to \(H \times W\).

The oil class, the rarest and most frequently confused class, is additionally supported by the OilPrototypeAttention module. Inspired by Mask2Former~\citep{cheng2022mask2former}, where masks are predicted from the similarity between pixel features and learnable query embeddings, we use a minimal variant with a single learnable prototype \(\boldsymbol{p} \in \mathbb{R}^{128}\) for the oil class. The D1 features are projected to \(\mathbf{F} = \operatorname{Conv}_{1\times1}(\mathbf{D}_1) \in \mathbb{R}^{128 \times H/2 \times W/2}\), and their cosine similarity with the prototype is added to the oil logit only:
\begin{equation}
s(i,j) = \left\langle \frac{\boldsymbol{F}(i,j)}{\lVert \boldsymbol{F}(i,j)\rVert},\, \frac{\boldsymbol{p}}{\lVert \boldsymbol{p}\rVert} \right\rangle,
\qquad
z'_c = z_c + \gamma_{\mathrm{proto}}\,\operatorname{Up}(s)\,\mathbf{1}[c=c_{\mathrm{oil}}],
\label{eq:oil_proto}
\end{equation}
where \(\operatorname{Up}\) interpolates the similarity map to the logit resolution and \(\gamma_{\mathrm{proto}}\) is a learnable scalar initialised to 0.5. Since the cosine similarity is bounded to \([-1, 1]\), no additional normalisation is required, and the logits of the other classes remain unchanged. The module adds approximately \(4.2 \times 10^3\) parameters (about 0.01\% of the model).

\subsection{Loss Function and Phase-Wise Schedule}\label{sec:loss}

The loss function is a weighted sum of five components: the base multiclass loss \(\mathcal{L}_{\mathrm{seg}}\), the deep supervision loss \(\mathcal{L}_{\mathrm{aux}}\), the multi-scale oil auxiliary loss \(\mathcal{L}_{\mathrm{ms}}\), and two binary oil-specific losses, Lovász-hinge \(\mathcal{L}_{\text{Lovász}}\) and asymmetric Tversky \(\mathcal{L}_{\mathrm{Tv}}\). The oil-specific losses are activated according to a phase-based schedule. The released code base also contains several auxiliary objectives (skeleton recall, signed-distance regression, prototype contrastive, boundary reconstruction, and triplet losses), all of which are disabled in the reported configuration.

\subsubsection{Base Multiclass Component}

The base component \(\mathcal{L}_{\mathrm{seg}}\) is the sum of a frequency-ratio cross-entropy (CE) and the multiclass Jaccard loss, both computed from logits perturbed by balancing logit variation (BLV) injection~\citep{wang2023blv}.

The first term adapts the mitigation factor of the Seesaw loss~\citep{wang2021seesaw} to pixel-wise segmentation; the compensation term of the original formulation is omitted. The class frequencies \(N_c\) are accumulated online during training, and the logit of each class \(c\) is shifted relative to the ground-truth class \(y_i\) of pixel \(i\):
\begin{equation}
z'_{c,i} = z_{c,i} + \log M_{y_i,c},\qquad
M_{y_i,c} =
\begin{cases}
\left(N_{y_i}/N_c\right)^{p}, & N_{y_i} < N_c,\\
1, & \text{otherwise},
\end{cases}
\label{eq:seesaw}
\end{equation}
with \(p = 0.8\), and the loss is the cross-entropy \(\mathrm{CE}(z', y)\). The direction of this adjustment differs from the original mitigation factor, which attenuates the penalty imposed on rare negative classes by samples of frequent classes: in our variant, for a pixel of a rarer class, the logits of more frequent competitors are lowered during training, which relaxes the margin required for rare-class pixels and reduces their contribution to the cross-entropy. Since the remaining components of the objective strongly emphasise the rare classes, this term acts as a counterweight that limits over-correction towards them; its effect is evaluated in Table~\ref{tab:loss_ablation}.

The multiclass soft Jaccard loss, computed from the softmax probabilities over all five classes, directly targets the IoU metric~\citep{berman2018lovasz}. Before both terms are computed, BLV injection adds channel-wise Gaussian noise with amplitude \(\sigma_c = \sqrt{\log(N_{\max}/N_c)}\) to the logits; the amplitude grows for rare classes, which smooths the decision boundary around them and reduces overconfident overfitting. The injection is used only during training. The same composite loss is applied to the deep supervision outputs at D2--D4 (Section~\ref{sec:decoder}).

\subsubsection{Losses Targeting the Oil Class}

Two losses directly optimise the binary `oil versus all other classes' task. Lovász-hinge~\citep{berman2018lovasz} is a convex piecewise-linear surrogate of the Jaccard index based on sorted errors and the Lovász extension. Instead of the raw oil logit used in the canonical binary form, we define the margin as the difference between the oil logit and the strongest competing logit, which is better suited to the multiclass setting:
\begin{equation}
m_i = z_{\mathrm{oil},i} - \max_{c\neq\mathrm{oil}} z_{c,i},\qquad
e_i = \max(0,\,1 - y_i m_i),\qquad
\mathcal{L}_{\text{Lovász}} = \sum_k e_{\pi(k)}\, g_k,
\label{eq:lovasz}
\end{equation}
where \(y_i = +1\) for oil pixels and \(-1\) otherwise, \(\pi\) sorts the errors in descending order, and \(g_k\) is the discrete derivative of the Jaccard loss with respect to the \(k\)-th sorted error~\citep{berman2018lovasz}.

The second loss is the asymmetric Tversky loss~\citep{salehi2017tversky} applied to the softmax probabilities of the oil channel with \(\alpha = 0.7\) for false negatives and \(\beta = 0.3\) for false positives. The Tversky index is computed per image and averaged over the batch, which prevents large slicks from dominating small ones. Since \(\alpha > \beta\), the optimisation is biased towards recall, which results in more complete delineation of oil slicks.

\subsubsection{Multi-Scale Oil Auxiliary Loss}

The oil auxiliary loss is applied to the four encoder stages. At each stage \(\mathbf{s}_k\) (\(k = 1,\ldots,4\); resolutions \(H/2\) to \(H/16\)), a \(1 \times 1\) convolution produces a single-channel oil logit map, to which the sum of binary cross-entropy and soft Dice losses is applied; the target mask is resized to the stage resolution by nearest-neighbour interpolation. The stage contributions are summed with weights \((0.40, 0.30, 0.20, 0.10)\), favouring higher resolutions. The loss enforces a consistent oil signal across the range of slick sizes and stabilises gradient propagation to the early encoder stages.
\subsubsection{Phase-Based Schedule}

The total loss at epoch \(k\) is
\begin{equation}
\mathcal{L}^{(k)} = \mathcal{L}_{\mathrm{seg}} + \mathcal{L}_{\mathrm{aux}}
+ w_{\mathrm{ms}}\,\mathcal{L}_{\mathrm{ms}}
+ w_{\mathrm{Tv}}^{(k)}\,\mathcal{L}_{\mathrm{Tv}}
+ w_{\mathrm{Lv}}^{(k)}\,\mathcal{L}_{\text{Lovász}},
\label{eq:total_loss}
\end{equation}
where \(w_{\mathrm{ms}} = 0.05\) is constant from the first epoch, while the oil-specific losses are introduced stepwise (Table~\ref{tab:loss_schedule}). The schedule follows a curriculum: the base multiclass segmentation is stabilised first, the recall-oriented Tversky loss is then added, and the Lovász surrogate of IoU is introduced last. From epoch 31 onwards, the composition of the loss remains fixed until the end of training.

\input{tables/table-2.tex}
\subsection{Metrics}\label{sec:metrics}

Segmentation quality is evaluated with the Intersection over Union (IoU) and its class-wise average, mIoU, the standard metrics for M4D. All metrics are computed at the dataset level: a single confusion matrix is accumulated over the whole test set, from which the true-positive (\(\mathrm{TP}_c\)), false-positive (\(\mathrm{FP}_c\)), and false-negative (\(\mathrm{FN}_c\)) pixel counts of each class \(c\) are obtained:
\begin{equation}
\mathrm{IoU}_c = \frac{\mathrm{TP}_c}{\mathrm{TP}_c+\mathrm{FP}_c+\mathrm{FN}_c},\qquad
\mathrm{mIoU} = \frac{1}{C}\sum_{c=1}^{C}\mathrm{IoU}_c,\qquad
\mathrm{F1} = \frac{2\,\mathrm{TP}}{2\,\mathrm{TP}+\mathrm{FP}+\mathrm{FN}},
\label{eq:metrics}
\end{equation}
where \(C = 5\) for M4D. Here \(C\) denotes the number of classes. Dataset-level aggregation avoids the instability of per-image averaging on images in which rare classes are absent.

In the binary oil/non-oil setting, F1, pixel accuracy (ACC), and the IoU of the oil class are reported, following~\citet{wang2025osmamba}. Recall is particularly important for operational monitoring, since a missed spill is more costly than a false alarm, which is consistent with the recall-oriented Tversky loss (Section~\ref{sec:loss}).

\subsection{Datasets and Preprocessing}\label{sec:data}

The primary dataset is the Oil Spill Detection (M4D) dataset~\citep{krestenitis2019,krestenitis2019mmm}, which contains 1112 Sentinel-1 C-band SAR images with a pixel spacing of \(10 \times 10\) m. According to its authors, only the VV band was processed: regions containing confirmed oil spills were cropped and rescaled to \(1250 \times 650\) pixels, radiometrically calibrated, filtered with a \(7 \times 7\) median filter to suppress speckle, and converted from decibels to linear intensity~\citep{krestenitis2019}. The dataset provides a fixed split into 1002 training and 110 test images, which is used in this work; no images are held out from the training split.

The images are distributed in a three-channel format, which is fed to the model as provided. They are scaled to \([0, 1]\) by division by 255 and resized to \(512 \times 512\) pixels with bilinear interpolation for images and nearest-neighbour interpolation for masks. Since the native aspect ratio (\(\approx 1.92\)) is not preserved, the resampling is anisotropic (scale factors of approximately 0.41 and 0.79 horizontally and vertically), which slightly distorts the shape of the slicks. Augmentation is limited to random horizontal and vertical flips.

For the binary oil/non-oil setting, the public Deep-SAR Oil Spill (SOS) dataset~\citep{zhu2022cbd} is used. It consists of two independent subsets. The PALSAR subset covers an incident in the Gulf of Mexico acquired by ALOS PALSAR (L-band, HH polarisation, pixel spacing 12.5 m) and contains 3877 patches of \(256 \times 256\) pixels, split into 3101 training and 776 test samples. The Sentinel subset covers an incident in the Persian Gulf acquired by Sentinel-1A (C-band, VV polarisation) and contains 4193 patches, split into 3354 training and 839 test samples. In both subsets, patches with a small oil fraction were removed by the dataset authors. Each patch is a single-channel SAR intensity image replicated across three channels to match the network input; the model is trained and tested separately on each subset at the native resolution of \(256 \times 256\).
\subsection{Training Configuration}\label{sec:training}

The model is trained from scratch, without pretraining on ImageNet or any other external dataset. We use AdamW~\citep{loshchilov2019adamw} with \(\beta_1 = 0.9\), \(\beta_2 = 0.999\), \(\varepsilon = 10^{-8}\), a peak learning rate of \(1 \times 10^{-4}\), and a weight decay of \(1 \times 10^{-2}\). The learning rate follows a cosine schedule (\(T_{\max} = 100\), \(\eta_{\min} = 0\)) without warm-up, and gradients are clipped to an L2 norm of 1.0. Training runs for 100 epochs on a single NVIDIA V100 GPU with FP16 mixed precision (PyTorch AMP), a batch size of 8, and gradient accumulation over 4 steps (effective batch size 32); gradient checkpointing is applied to the third and fourth encoder stages. All experiments use a fixed random seed (42).

All convolutional and linear layers use the default PyTorch initialisation, normalisation layers are initialised with unit weights and zero biases, and the oil prototype is drawn from \(\mathcal{N}(0, 0.02^2)\); the initial values of the learnable gates are given in Sections~\ref{sec:encoder}--\ref{sec:head}. The BLV amplitudes are computed from the class frequencies of the training split before the first epoch.

Both datasets provide only training and test splits. Following the evaluation protocol of the original M4D benchmark~\citep{krestenitis2019}, we evaluated the test split after every epoch. We used the same protocol for the SOS subsets and all ablation configurations.

On SOS, all hyperparameters, including the learning rate, the loss weights, and the phase schedule, are kept identical to those used on M4D; the only differences are the input resolution (native \(256 \times 256\) patches instead of resized \(512 \times 512\) images) and the number of classes (two instead of five).

\section{Results}\label{sec:results}

\subsection{Comparison with State-of-the-Art Methods on M4D}\label{sec:m4d}

Mamba-oil is compared on the M4D test split with convolutional encoder--decoders (U-Net~\citep{ronneberger2015}, LinkNet~\citep{chaurasia2017linknet}, PSPNet~\citep{zhao2017pspnet}, and DeepLab v2/v3+~\citep{chen2017deeplab,chen2018deeplab}), SAM-based methods (YOLOv8-SAM and SAM-OIL~\citep{wu2024samoil}), and the SSM-based OSDMamba~\citep{chen2025osdmamba}. The metrics of the competing methods are taken from~\citet{chen2025osdmamba}, where the CNN results are those of the original M4D benchmark~\citep{krestenitis2019}. All methods use the same fixed split of 1002 training and 110 test images, and Mamba-oil is evaluated according to the protocol described in Section~\ref{sec:training}. Note that, unlike OSDMamba, which initialises its encoder with ImageNet weights, Mamba-oil is trained from scratch.

\input{tables/table-3.tex}

Mamba-oil achieves the highest mIoU (0.7251) among the compared methods, 2.26 percentage points above OSDMamba and 1.66 above the recent MambaMPD. Its look-alike IoU (0.6123) is second only to TransOilSeg (0.6241) and exceeds that of OSDMamba and MambaMPD by 13.66 and 17.63 percentage points, respectively. For the oil class (0.6055), Mamba-oil outperforms the CNN- and SAM-based methods but remains below TransOilSeg, OSDMamba, and MambaMPD (\(-0.83\), \(-5.04\), and \(-7.65\) percentage points). The model achieves the best IoU for land (0.9609) and the second-best for sea (0.9662). For ships (0.4806), it outperforms OSDMamba and all CNN models but is surpassed by SAM-OIL, YOLOv8-SAM, and MambaMPD.

\subsection{Model Efficiency}\label{sec:efficiency}

Practical applicability to operational monitoring also depends on model size. Mamba-oil contains \(43.3 \times 10^6\) parameters (Table~\ref{tab:params}), approximately 2.5 times fewer than OSDMamba (\(110 \times 10^6\)~\citep{chen2025osdmamba}), while achieving a higher mIoU on M4D (Table~\ref{tab:m4d}) without pretraining on external data. This indicates that explicit physical priors and oil-oriented modules can be a more parameter-efficient route to accuracy than increasing encoder capacity.

\subsection{Results on SOS (Binary Setting)}\label{sec:sos}

To assess transferability to other sensors and polarisations, Mamba-oil is evaluated in the binary oil/non-oil setting on the two independent subsets of the SOS dataset~\citep{zhu2022cbd}: PALSAR (L-band, HH) and Sentinel-1 (C-band, VV). The model is trained separately on each subset with the configuration described in Sections~\ref{sec:data} and~\ref{sec:training}. The results are presented in Table~\ref{tab:sos}; the metrics of the competing methods are taken from~\citet{wang2025osmamba}.

\input{tables/table-4.tex}

On Sentinel-1, Mamba-oil achieves the best results on all three metrics, exceeding OS-Mamba by 2.42 percentage points in F1, 1.79 in ACC, and 3.78 in oil IoU. On PALSAR, it ranks third, behind OS-Mamba and VM-UNet but ahead of all CNN- and transformer-based methods; its recall (0.860) is markedly higher than its precision (0.735), consistent with the recall-oriented Tversky loss. The weaker result on PALSAR may be related to the L-band HH data differing from the C-band VV imagery for which the model priors were designed and tuned on M4D.

\subsection{Ablation Study of Architectural Components}\label{sec:ablation_arch}

The contribution of each architectural component is assessed with a leave-one-out ablation: in each configuration, one component is disabled while all other components and the training strategy are kept unchanged. All metrics are measured on the M4D test split (Table~\ref{tab:ablation_components}).

\input{tables/table-5.tex}

\begin{figure}[htbp]
\centering
\includegraphics[width=\textwidth]{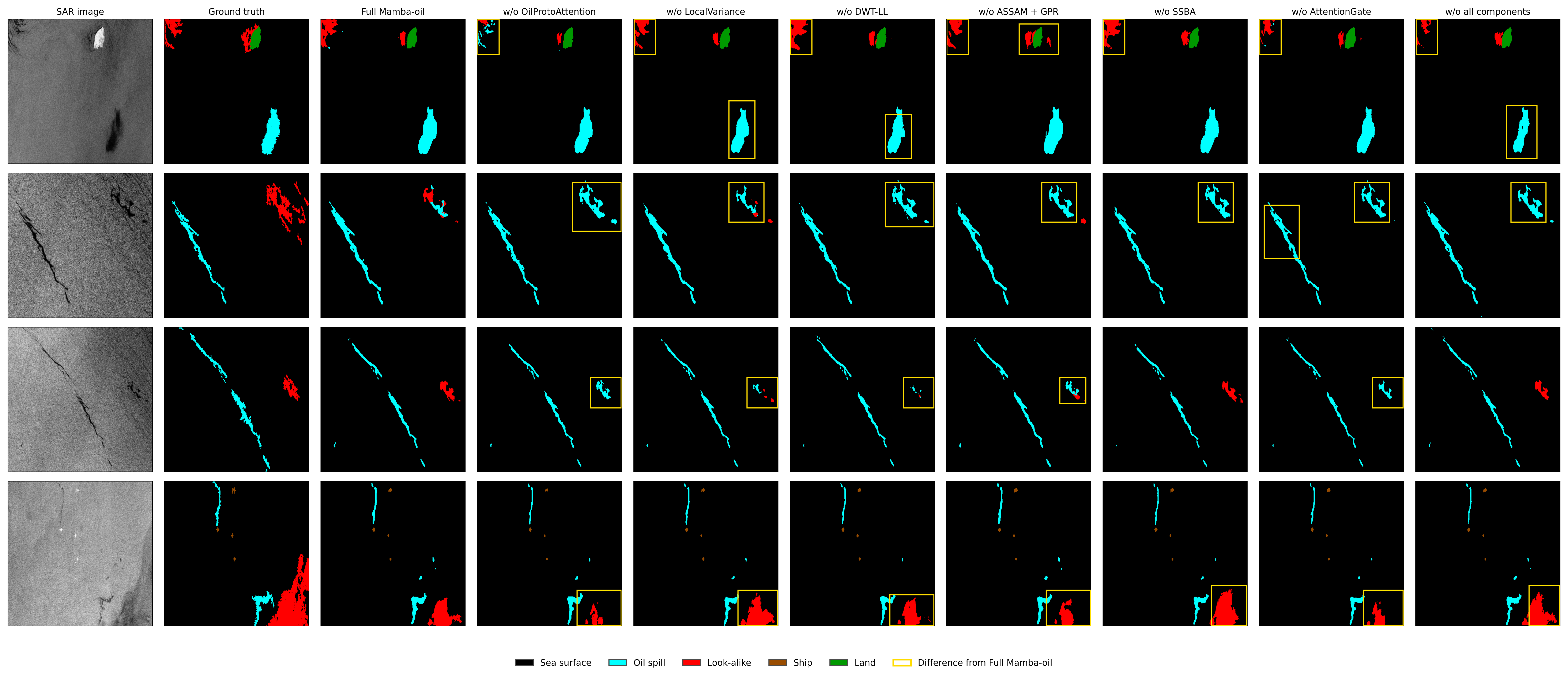}
\caption{Qualitative comparison of ablation configurations on representative M4D test images. From left to right, the columns show the input SAR image, ground-truth mask, full Mamba-oil, and ablations omitting OilPrototypeAttention, LocalVarianceChannel, DWT-LL, ASSAM + GPR, SSBA, AttentionGate, and all ablated components, respectively. The class colours are given in the legend.}
\label{fig:ablation}
\end{figure}

Removing any component decreases mIoU relative to the full model (0.7251; Table~\ref{tab:ablation_components}), and qualitative examples are shown in Figure~\ref{fig:ablation}. Since all results were obtained with a single random seed, differences of 1--3 percentage points in mIoU should be interpreted with caution; the effects on the classes targeted by each component are, however, considerably larger. The dominant sea and land classes are nearly saturated and change by less than about 1 percentage point in all configurations.

LocalVarianceChannel is critical for the look-alike class: its removal causes the largest drop for this class (\(-6.21\) percentage points), consistent with the physical motivation of the channel. SSBA has the smallest effect on mIoU (\(-1.60\) percentage points) but the largest effect on oil IoU (\(-5.29\) percentage points), while the look-alike IoU increases without it (\(+1.33\)), indicating that the module shifts the balance towards more complete oil delineation. The stage-4 modules ASSAM and GPR cause the largest drop in mIoU (\(-2.77\) percentage points) and affect all rare classes (oil \(-3.74\), look-alike \(-4.64\)). OilPrototypeAttention improves the oil class (\(-2.83\) percentage points when removed), and the DWT-LL branch mainly improves the discrimination of look-alikes (\(-1.89\)) rather than the oil class itself. AttentionGate makes a moderate contribution to all rare classes. Notably, the three priors (LocalVarianceChannel, DWT-LL, and OilPrototypeAttention) together account for less than 1.4\% of the model parameters (Table~\ref{tab:params}), so their class-specific gains come at a negligible cost.

\subsection{Ablation Study of the Loss Function}\label{sec:ablation_loss}
The loss components are evaluated in the same manner: in each configuration, one component is disabled or replaced, while the architecture and training strategy are kept unchanged (Table~\ref{tab:loss_ablation}).
\input{tables/table-6.tex}

All configurations score below the full loss (Table~\ref{tab:loss_ablation}), although differences of about 1 percentage point or less are of the order of the expected run-to-run variation and should be interpreted with caution. The largest effect is caused by replacing the frequency-ratio cross-entropy with class-weighted cross-entropy (\(-3.59\) percentage points), mainly owing to the ship class (\(-14.09\) percentage points) and land (\(-3.01\)), which supports its role as a counterweight to the strong rare-class emphasis of the other terms (Section~\ref{sec:loss}). Deep supervision and the phase-based schedule are the next most important components (\(-1.74\) and \(-1.57\) percentage points); the former mainly affects ships (\(-6.02\)), and the latter look-alikes (\(-2.45\)).

The oil-specific terms behave as intended. Removing the recall-oriented Tversky loss causes the largest drop in oil IoU among all configurations (\(-6.39\) percentage points), while the look-alike IoU increases slightly (\(+1.50\)), reflecting the trade-off between the two classes. Removing BLV injection also mainly affects oil (\(-3.88\)). The Lovász term has the smallest effect on mIoU (\(-0.76\) percentage points) but primarily targets the oil class, whose IoU decreases by 2.12 percentage points without it. Replacing Jaccard with Dice reduces mIoU by 1.09 percentage points, mainly owing to the oil and ship classes (\(-2.28\) and \(-4.71\)). Both terms are used only during training and do not affect the model size or inference cost.

\subsection{Error Analysis}\label{sec:errors}

\begin{figure}[htbp]
\centering
\includegraphics[width=.87\linewidth]{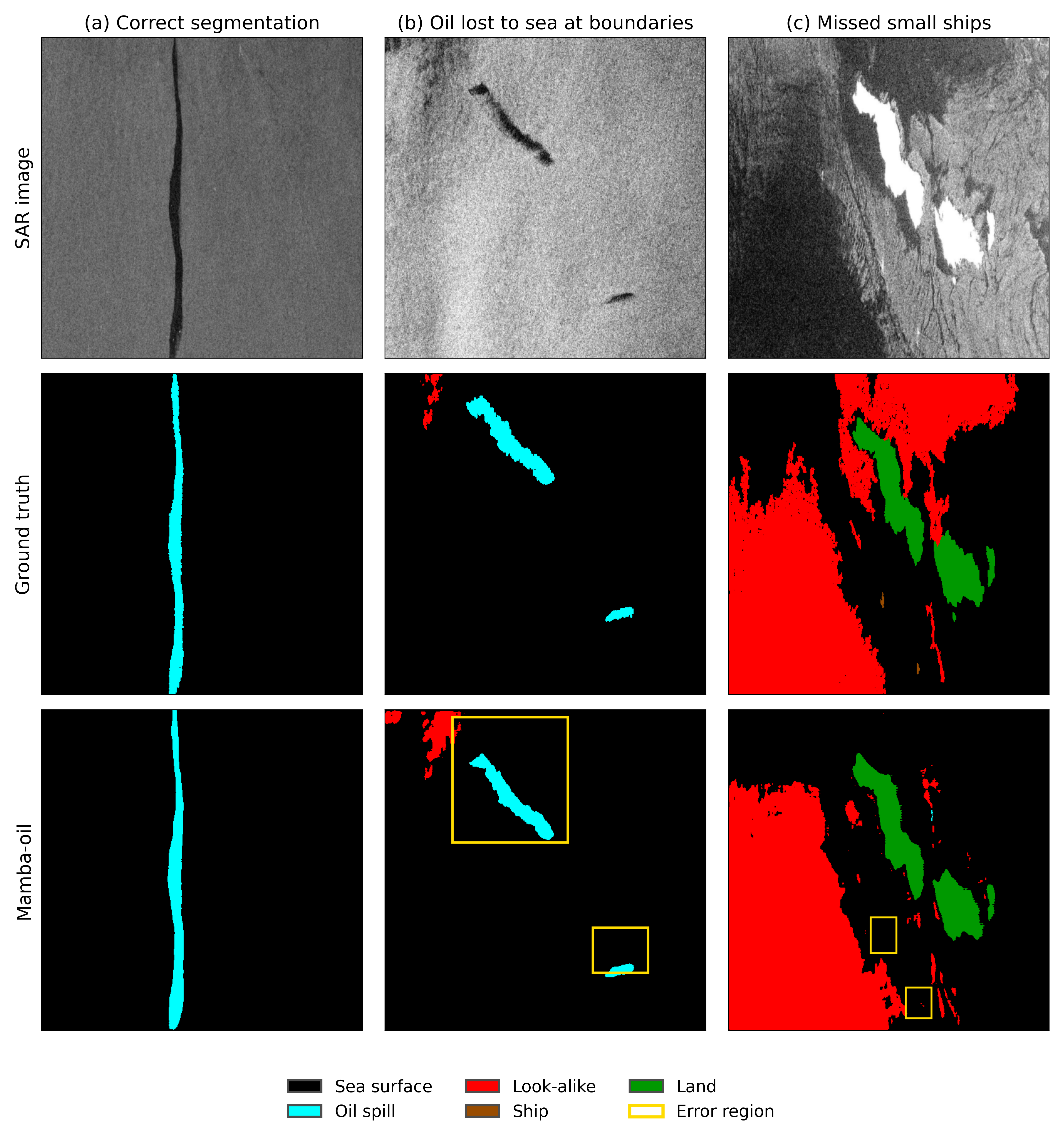}
\caption{Examples of segmentation on the M4D test split. Rows: input SAR image, ground truth, and Mamba-oil prediction. (\textbf{a}) Correct segmentation of an elongated oil spill; (\textbf{b}) eroded slick boundaries, where oil pixels along the margins are assigned to sea; (\textbf{c}) missed small ships, together with an extensive look-alike region that is largely assigned to sea. Yellow boxes mark error regions; the class colours are given in the legend.}
\label{fig:errors}
\end{figure}

The row-normalised confusion matrix of the full model on the M4D test split is given in Table~\ref{tab:confusion}. Direct confusion between oil and look-alikes is low: only 1.8\% of oil pixels are predicted as look-alike and 1.3\% of look-alike pixels as oil. The dominant source of error is instead the delineation of dark features against the sea background: 19.9\% of oil pixels and 19.4\% of look-alike pixels are assigned to sea, and sea pixels account for 79\% of the false-positive oil pixels and 99\% of the false-positive look-alike pixels. These errors concentrate along the diffuse margins of slicks and look-alikes, where the transition between damped and undamped sea surface is gradual (Figure~\ref{fig:errors}). Ships remain the most difficult class (IoU 0.4806, Table~\ref{tab:m4d}): their recall is 66.3\%, and 92\% of the missed ship pixels are assigned to sea, which reflects the small size of vessels, further reduced by the anisotropic resampling to \(512 \times 512\) pixels.

\input{tables/table-7.tex}

\section{Discussion}\label{sec:discussion}

The results support the central hypothesis of this work: combining selective state-space models with explicit physical priors improves segmentation quality while requiring substantially fewer parameters than scaling the SSM backbone. OSDMamba~\citep{chen2025osdmamba} relies on a deeper encoder (nine blocks in the third stage), ImageNet pretraining, and approximately \(110 \times 10^6\) parameters; Mamba-oil, trained from scratch with \(43.3 \times 10^6\) parameters, achieves a 2.26 percentage point higher mIoU on M4D. Increasing capacity is therefore not the only route to accuracy in this task.

The proposed priors address complementary aspects of the problem. The local-variance channel introduces a second-order statistical feature at the input, which helps separate oil from look-alikes already at the early stages; the DWT-LL branch supplies the low-frequency response characteristic of mature slicks to the bottleneck; and OilPrototypeAttention adds class-specific evidence for the rarest target class. The large increase in look-alike IoU (\(+13.66\) percentage points relative to OSDMamba) is consistent with the combined effect of these priors on the most difficult pair of classes, and the ablation study confirms that the local-variance channel contributes most to this class.

At the same time, Mamba-oil remains below OSDMamba and MambaMPD in oil IoU (\(-5.04\) and \(-7.65\) percentage points). This can be interpreted as a trade-off: under a smaller parameter budget, the model shifts the balance towards discriminating oil from look-alikes rather than maximising the coverage of the oil class alone. The same trade-off is visible across recent methods: MambaMPD attains the highest oil IoU but a low look-alike IoU, whereas TransOilSeg shows the opposite pattern (Table~\ref{tab:m4d}); Mamba-oil achieves the best balance between the two classes in terms of mIoU. The confusion matrix supports this interpretation: oil and look-alikes are rarely confused with each other, and most oil errors arise at the boundary with the sea (Section~\ref{sec:errors}). This trade-off is specific to the multiclass M4D setting, in which look-alikes are labelled as a separate class. In the binary SOS setting, where this ambiguity is absent, Mamba-oil achieves the best results on Sentinel-1 among the methods compared under a common protocol but ranks behind OS-Mamba and VM-UNet on the L-band PALSAR subset (Table~\ref{tab:sos}).
\subsection{Limitations}

This work has several limitations. First, M4D contains only Sentinel-1 C-band VV images; generalisation to other sensors (e.g., RADARSAT-2 and TerraSAR-X) and polarisation modes requires further validation, which is only partly addressed by the SOS experiments with L-band ALOS PALSAR data. Second, one-dimensional selective scanning, even with the zigzag order, does not provide fully isotropic modelling of the two-dimensional context, which contributes to missed detections of small ships. Third, the test split of M4D is relatively small (110 images), and all results were obtained with a single random seed; differences of 1--3 percentage points in the ablation studies should therefore be interpreted with caution. Future work will address evaluation across a broader range of sensors and acquisition conditions and the segmentation of the most difficult classes.

\section{Conclusions}\label{sec:conclusions}

This paper proposed Mamba-oil, a hybrid network for five-class semantic segmentation of SAR images for oil spill detection. The model combines a four-stage VSS encoder with depths (2, 2, 4, 2), an asymmetric ConvSSM decoder, and three priors: a local-variance input channel, a Haar low-frequency branch, and prototype-based attention for the oil class. It is trained with a phase-scheduled loss that combines a frequency-ratio cross-entropy, multiclass Jaccard loss with BLV injection, deep supervision, and oil-specific Lovász-hinge, asymmetric Tversky, and multi-scale auxiliary terms.

On M4D, Mamba-oil achieves an mIoU of 0.7251, an oil IoU of 0.6055, and a look-alike IoU of 0.6123, outperforming OSDMamba~\citep{chen2025osdmamba} by 2.26 percentage points in mIoU with approximately 2.5 times fewer parameters (\(43.3 \times 10^6\) vs. \(110 \times 10^6\)) and without pretraining on external data. On the binary SOS benchmark, it achieves the best results on the Sentinel-1 subset and remains competitive on the L-band PALSAR subset.
These results show that combining selective state-space models with explicit physical priors and an IoU-oriented loss is an effective approach to oil spill segmentation in SAR images.

\section*{Acknowledgements}
The authors thank the ROBORDER project and the Information Technologies Institute of the Centre for Research and Technology Hellas (CERTH-ITI) for providing the Oil Spill Detection dataset. The M4D imagery contains modified Copernicus Sentinel data (2015--2017), processed by the M4D dataset providers. The providers used EMSA CleanSeaNet records to identify the locations and times of oil spills.

\section*{Disclosure of interest}
The authors report no conflict of interest.

\section*{Funding}
No funding was obtained for this research.

\section*{Declaration of generative AI use}
The authors used Claude Opus 5.5 (Anthropic) to help translate the manuscript into English and write code for the study. Artem Vrenev verified the accuracy of the translation and takes responsibility for it. The authors reviewed and edited the AI-assisted code and take full responsibility for the content of this manuscript.

\section*{Data availability statement}
The Oil Spill Detection (M4D) dataset~\citep{krestenitis2019,krestenitis2019mmm} was obtained from the ROBORDER project under its terms of use and is available from the dataset providers upon request (\url{https://mklab.iti.gr/results/oil-spill-detection-dataset/}). The SOS dataset is described by \citet{zhu2022cbd}. The source code will be made available at \url{https://github.com/Deralo1/Mamba-OIL}.

\bibliographystyle{abbrvnat}
\bibliography{references}

\end{document}

%% file: tables/table-1.tex
\begin{table}[htbp]
\centering
\caption{Distribution of parameters of the Mamba-oil model at inference.}
\label{tab:params}
\small
\setlength{\tabcolsep}{6pt}
\renewcommand{\arraystretch}{1.12}
\begin{tabularx}{\linewidth}{@{}Ycc@{}}
\toprule
\textbf{Component} & \textbf{Parameters, $\times 10^{6}$} & \textbf{Share, \%} \\
\midrule
LocalVarianceChannel & 0 & 0.00 \\
ConvStem & 0.024 & 0.06 \\
VSS encoder, stages 1--3 & 3.678 & 8.50 \\
VSS encoder, stage 4 (incl. GPR and ASSAM) & 9.562 & 22.09 \\
RCBA bottleneck & 4.770 & 11.02 \\
DWT-LL branch and projector & 0.595 & 1.37 \\
ConvSSM decoder D4--D1 (incl. SSBA and AttentionGate) & 24.658 & 56.96 \\
Segmentation head & 0.0002 & $<0.01$ \\
OilPrototypeAttention & 0.0042 & 0.01 \\
\midrule
\textbf{Total} & \textbf{43.291} & \textbf{100.0} \\
\bottomrule
\end{tabularx}
\end{table}

%% file: tables/table-2.tex
\begin{table}[htbp]
\centering
\caption{Phase-based weight schedule of the loss function.}
\label{tab:loss_schedule}
\small
\setlength{\tabcolsep}{6pt}
\renewcommand{\arraystretch}{1.12}
\begin{tabularx}{\linewidth}{@{}Yccc@{}}
\toprule
\textbf{Component} & \textbf{Phase 1 (1--10)} & \textbf{Phase 2 (11--30)} & \textbf{Phase 3 (31--100)} \\
\midrule
Frequency-ratio CE & 1.0 & 1.0 & 1.0 \\
Jaccard & 1.0 & 1.0 & 1.0 \\
Deep supervision (\(\mathcal{L}_{\mathrm{aux}}\)) & 1.0 & 1.0 & 1.0 \\
BLV noise & on & on & on \\
Oil multi-scale auxiliary (\(\mathcal{L}_{\mathrm{ms}}\)) & 0.05 & 0.05 & 0.05 \\
Tversky\(_{\mathrm{oil}}\) (\(\alpha = 0.7\)) & 0 & 0.10 & 0.10 \\
Lovász\(_{\mathrm{oil}}\) & 0 & 0 & 0.15 \\
\bottomrule
\end{tabularx}
\end{table}

%% file: tables/table-3.tex
\begin{table}[htbp]
\centering
\caption{Comparison with state-of-the-art methods on M4D (multiclass setting). Metrics of the competing methods are taken from~\citet{chen2025osdmamba,chen2026mambampd}; \(\dagger\) denotes a preprint. The best value in each column is shown in bold.}
\label{tab:m4d}
\small
\setlength{\tabcolsep}{4pt}
\renewcommand{\arraystretch}{1.12}
\begin{tabularx}{\linewidth}{@{}lYcccccc@{}}
\toprule
\textbf{Family} & \textbf{Model} & \textbf{mIoU} & \textbf{Sea} & \textbf{Oil} & \textbf{Look-alike} & \textbf{Ship} & \textbf{Land} \\
\midrule
CNN & U-Net~\citep{ronneberger2015} & 0.6497 & 0.9390 & 0.5379 & 0.3955 & 0.4493 & 0.9268 \\
CNN & LinkNet~\citep{chaurasia2017linknet} & 0.6479 & 0.9499 & 0.5153 & 0.4324 & 0.4023 & 0.9397 \\
CNN & PSPNet~\citep{zhao2017pspnet} & 0.5560 & 0.9278 & 0.4010 & 0.3379 & 0.2442 & 0.8690 \\
CNN & DeepLab v2~\citep{chen2017deeplab} & 0.4927 & 0.9409 & 0.2557 & 0.4030 & 0.1141 & 0.7499 \\
CNN & DeepLab v3+~\citep{chen2018deeplab} & 0.6506 & 0.9643 & 0.5338 & 0.5540 & 0.2763 & 0.9244 \\
Transformer & TransOilSeg~\citep{chai2025transoilseg} & 0.6974 & \textbf{0.9702} & 0.6138 & \textbf{0.6241} & 0.3349 & 0.9439 \\
SAM & YOLOv8-SAM~\citep{wu2024samoil} & 0.6489 & 0.9434 & 0.4184 & 0.4815 & 0.5248 & 0.8765 \\
SAM & SAM-OIL~\citep{wu2024samoil} & 0.6952 & 0.9605 & 0.5160 & 0.5560 & \textbf{0.5255} & 0.9181 \\
SSM & OSDMamba~\citep{chen2025osdmamba} & 0.7025 & 0.9647 & 0.6559 & 0.4757 & 0.4685 & 0.9476 \\
SSM & MambaMPD\textsuperscript{\(\dagger\)}~\citep{chen2026mambampd} & 0.7085 & 0.9630 & \textbf{0.6820} & 0.4360 & 0.5236 & 0.9379 \\
SSM & Mamba-oil (ours) & \textbf{0.7251} & 0.9662 & 0.6055 & 0.6123 & 0.4806 & \textbf{0.9609} \\
\bottomrule
\end{tabularx}
\end{table}

%% file: tables/table-4.tex
\begin{table}[htbp]
\centering
\caption{Results on the SOS dataset (binary setting). Metrics of the competing methods are taken from~\citet{wang2025osmamba}, where the oil-class IoU is reported as mIoU. The best value in each column is shown in bold.}
\label{tab:sos}
\small
\setlength{\tabcolsep}{4pt}
\renewcommand{\arraystretch}{1.12}
\begin{tabularx}{\linewidth}{@{}lYcccccc@{}}
\toprule
& & \multicolumn{3}{c}{\textbf{PALSAR}} & \multicolumn{3}{c}{\textbf{Sentinel-1}} \\
\cmidrule(lr){3-5}\cmidrule(lr){6-8}
\textbf{Family} & \textbf{Model} & \textbf{F1} & \textbf{ACC} & \textbf{IoU\(_{\mathrm{oil}}\)} & \textbf{F1} & \textbf{ACC} & \textbf{IoU\(_{\mathrm{oil}}\)} \\
\midrule
CNN & FCN~\citep{long2015fcn} & 0.7157 & 0.8621 & 0.5999 & 0.7381 & 0.8761 & 0.6294 \\
CNN & SegNet~\citep{badrinarayanan2017segnet} & 0.7270 & 0.8807 & 0.6106 & 0.7280 & 0.8583 & 0.6162 \\
CNN & U-Net~\citep{ronneberger2015} & 0.7347 & 0.8836 & 0.6217 & 0.7362 & 0.8599 & 0.6249 \\
CNN & UNet++~\citep{zhou2018unetpp} & 0.7206 & 0.8557 & 0.6040 & 0.7227 & 0.8771 & 0.6101 \\
CNN & Attention U-Net~\citep{oktay2018attention} & 0.7187 & 0.8728 & 0.6025 & 0.7316 & 0.8595 & 0.6193 \\
CNN & DeepLab v3+~\citep{chen2018deeplab} & 0.7306 & 0.8818 & 0.6148 & 0.7375 & 0.8655 & 0.6289 \\
Transformer & TransUNet~\citep{chen2021transunet} & 0.7069 & 0.8481 & 0.5881 & 0.7169 & 0.8728 & 0.6073 \\
Transformer & Swin-Unet~\citep{cao2022swinunet} & 0.6219 & 0.7400 & 0.4933 & 0.5424 & 0.8474 & 0.4230 \\
SSM & VM-UNet~\citep{ruan2024vmunet} & 0.8033 & 0.9324 & 0.6711 & 0.8333 & 0.8852 & 0.7142 \\
SSM & OS-Mamba~\citep{wang2025osmamba} & \textbf{0.8158} & \textbf{0.9346} & \textbf{0.6888} & 0.8564 & 0.8998 & 0.7489 \\
SSM & Mamba-oil (ours) & 0.7923 & 0.9242 & 0.6560 & \textbf{0.8806} & \textbf{0.9177} & \textbf{0.7867} \\
\bottomrule
\end{tabularx}
\end{table}

%% file: tables/table-5.tex
\begin{table}[htbp]
\centering
\caption{Ablation of the architectural components of Mamba-oil on M4D. \(\bigstar\) denotes the full model; \(\Delta\)mIoU is the change relative to it.}
\label{tab:ablation_components}
\small
\setlength{\tabcolsep}{4pt}
\renewcommand{\arraystretch}{1.12}
\begin{tabularx}{\linewidth}{@{}Yccccccc@{}}
\toprule
\textbf{Configuration} & \textbf{mIoU} & \textbf{\(\Delta\)mIoU} & \textbf{Oil} & \textbf{Look-alike} & \textbf{Ship} & \textbf{Sea} & \textbf{Land} \\
\midrule
\textbf{Full Mamba-oil (\(\bigstar\))} & \textbf{0.7251} & --- & \textbf{0.6055} & \textbf{0.6123} & \textbf{0.4806} & \textbf{0.9662} & \textbf{0.9609} \\
\(-\) OilPrototypeAttention & 0.7022 & \(-0.0229\) & 0.5772 & 0.6006 & 0.4135 & 0.9688 & 0.9593 \\
\(-\) LocalVarianceChannel & 0.7019 & \(-0.0232\) & 0.5851 & 0.5502 & 0.4469 & 0.9660 & 0.9613 \\
\(-\) DWT-LL branch & 0.7062 & \(-0.0189\) & 0.6012 & 0.5934 & 0.4173 & 0.9664 & 0.9526 \\
\(-\) ASSAM + GPR (stage 4) & 0.6974 & \(-0.0277\) & 0.5681 & 0.5659 & 0.4310 & 0.9670 & 0.9552 \\
\(-\) SSBA (stage D3) & 0.7091 & \(-0.0160\) & 0.5526 & 0.6256 & 0.4423 & 0.9698 & 0.9550 \\
\(-\) AttentionGate (all skip connections) & 0.7041 & \(-0.0210\) & 0.5801 & 0.5961 & 0.4161 & 0.9675 & 0.9607 \\
\bottomrule
\end{tabularx}
\end{table}

%% file: tables/table-6.tex
\begin{table}[htbp]
\centering
\caption{Ablation of the loss components of Mamba-oil on M4D. \(\bigstar\) denotes the full configuration; \(\Delta\)mIoU is the change relative to it.}
\label{tab:loss_ablation}
\small
\setlength{\tabcolsep}{4pt}
\renewcommand{\arraystretch}{1.12}
\begin{tabularx}{\linewidth}{@{}Yccccccc@{}}
\toprule
\textbf{Configuration} & \textbf{mIoU} & \textbf{\(\Delta\)mIoU} & \textbf{Oil} & \textbf{Look-alike} & \textbf{Ship} & \textbf{Sea} & \textbf{Land} \\
\midrule
\textbf{Full loss (\(\bigstar\))} & \textbf{0.7251} & --- & \textbf{0.6055} & \textbf{0.6123} & \textbf{0.4806} & \textbf{0.9662} & \textbf{0.9609} \\
Jaccard \(\rightarrow\) Dice & 0.7142 & \(-0.0109\) & 0.5827 & 0.6267 & 0.4335 & 0.9699 & 0.9581 \\
Frequency-ratio CE \(\rightarrow\) weighted CE & 0.6892 & \(-0.0359\) & 0.5849 & 0.6237 & 0.3397 & 0.9671 & 0.9308 \\
\(-\) BLV noise & 0.7112 & \(-0.0139\) & 0.5667 & 0.6017 & 0.4554 & 0.9695 & 0.9625 \\
\(-\) Lovász\(_{\mathrm{oil}}\) & 0.7175 & \(-0.0076\) & 0.5843 & 0.6137 & 0.4672 & 0.9689 & 0.9536 \\
\(-\) Tversky\(_{\mathrm{oil}}\) & 0.7140 & \(-0.0111\) & 0.5416 & 0.6273 & 0.4724 & 0.9691 & 0.9596 \\
\(-\) Oil multi-scale auxiliary & 0.7143 & \(-0.0108\) & 0.5880 & 0.6093 & 0.4450 & 0.9698 & 0.9593 \\
\(-\) Deep supervision & 0.7077 & \(-0.0174\) & 0.5886 & 0.6006 & 0.4204 & 0.9679 & 0.9611 \\
Without phase-based schedule & 0.7094 & \(-0.0157\) & 0.5763 & 0.5878 & 0.4611 & 0.9679 & 0.9542 \\
\bottomrule
\end{tabularx}
\end{table}

%% file: tables/table-7.tex
\begin{table}[htbp]
\centering
\caption{Row-normalised confusion matrix (\%) of the full Mamba-oil model on the M4D test split. Rows correspond to the ground-truth classes and columns to the predicted classes.}
\label{tab:confusion}
\small
\setlength{\tabcolsep}{9pt}
\renewcommand{\arraystretch}{1.12}
\begin{tabularx}{\linewidth}{@{}Yccccc@{}}
\toprule
\textbf{Ground truth} & \textbf{Sea} & \textbf{Oil} & \textbf{Look-alike} & \textbf{Ship} & \textbf{Land} \\
\midrule
Sea & \textbf{97.97} & 0.27 & 1.66 & 0.01 & 0.09 \\
Oil & 19.85 & \textbf{78.37} & 1.77 & 0.01 & 0.00 \\
Look-alike & 19.43 & 1.28 & \textbf{79.20} & 0.00 & 0.09 \\
Ship & 31.12 & 0.81 & 1.76 & \textbf{66.31} & 0.00 \\
Land & 1.33 & 0.00 & 0.03 & 0.01 & \textbf{98.63} \\
\bottomrule
\end{tabularx}
\end{table}